\documentclass[letterpaper,10pt]{article}
\usepackage[preprint]{aaai2027}
\usepackage[utf8]{inputenc}
\usepackage[hyphens]{url}
\usepackage{graphicx}
\usepackage{natbib}
\usepackage{caption}
\usepackage{subcaption,booktabs,xcolor,listings}
\usepackage{amsmath,amssymb}
\usepackage[ruled,vlined]{algorithm2e}
\usepackage{bbding}
\usepackage{tikz}
\newcommand*\circled[1]{\tikz[baseline=(char.base)]{\node[shape=circle,draw,white,fill=black,inner sep=1pt] (char) {#1};}}
\title{ExecDroid: A State-Aware Compilation and Execution Framework for Efficient Mobile Automation}
\author{%
Jianning Zhang\textsuperscript{1},
Shengyuan Ye\textsuperscript{2},
LieKang Zeng\textsuperscript{3},
Xu Chen\textsuperscript{1}\corresponding
}
\affiliations{%
\textsuperscript{1}School of Computer Science and Engineering, Sun Yat-sen University, Guangzhou, China\\
\textsuperscript{2}Power Dispatch Control Center, Guangdong Power Grid Co., Ltd., Guangzhou, China\\
\textsuperscript{3}The Chinese University of Hong Kong, Hong Kong SAR, China\\
\texttt{zhangjn86@mail2.sysu.edu.cn}\\
\texttt{brandonye@foxmail.com}\\
\texttt{lkzeng@cuhk.edu.hk}\\
\texttt{chenxu35@mail.sysu.edu.cn}
}
\begin{document}
\maketitle
\begin{abstract}
Recent advances in Multimodal Large Language Models (MLLMs) have enabled mobile GUI agents to autonomously perform complex tasks. However, existing agents mainly follow the ReAct-based paradigm, repeatedly invoking MLLMs for perception, reasoning, and action generation, incurring substantial latency and token consumption. Memory-augmented methods reuse interaction trajectories but still require step-by-step MLLM reasoning. Reusable procedure-based approaches reduce reasoning overhead but often offer limited execution flexibility or require additional model involvement. We propose \textbf{ExecDroid}, a device-cloud collaborative framework that compiles interaction trajectories into reusable \textbf{Agentic Execution Programs (AEPs)} for efficient mobile automation. AEPs encode executable GUI logic with structured control flows, parameters, and state constraints, enabling state-aware closed-loop on-device execution without repeated online MLLM reasoning. Execution feedback drives failure correction and AEP recompilation for continual evolution. Experiments on AndroidWorld show competitive success rates, with AEP reuse reducing latency by over 83\% and token consumption by over 99\% compared with the ReAct-based DroidRun. ExecDroid also maintains an 81.3\% success rate using a 2B model for AEP retrieval and instantiation.
\end{abstract}

\noindent\textbf{Code:} \url{https://github.com/zjn-astonishe/ExecDroid}

\section{Introduction}

Graphical User Interfaces (GUIs) have long served as the primary medium for human–computer interaction. Recent advances in Multimodal Large Language Models (MLLMs) have enabled mobile GUI agents to directly perceive graphical user interfaces, interpret natural language instructions, and autonomously perform GUI interactions such as tapping, swiping, and text input \cite{nguyen2025gui,zhang2025largelanguagemodelbrainedgui,hu2025osagentssurveymllmbased,liu2025llmpoweredguiagentsphone,ICLR2025_4ca0e369}. These advances position mobile GUI agents as promising general-purpose digital assistants.

\begin{figure}[t]
    \centering
    \includegraphics[width=.69\linewidth]{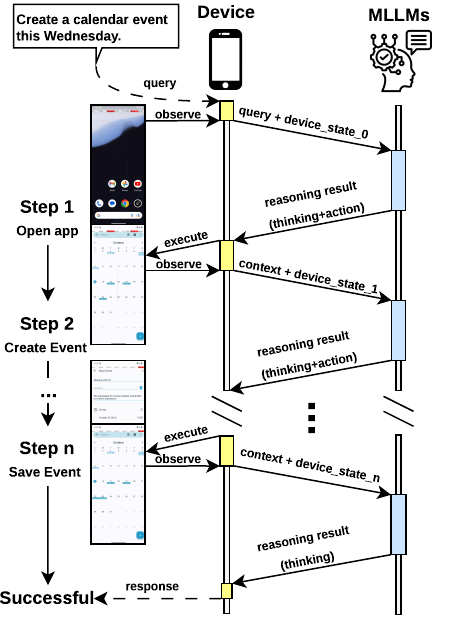}
    \caption{ReAct-based mobile GUI agents with iterative perception, reasoning, and execution.}
    \label{fig:gui_agent_macro}
\end{figure}

Nevertheless, the practical deployment of mobile GUI agents remains constrained by their execution inefficiency. As illustrated in Figure~\ref{fig:gui_agent_macro}, most existing mobile GUI agents follow the ReAct-based paradigm \cite{yao2023reactsynergizingreasoningacting}, where MLLMs are repeatedly invoked to perceive the interface, infer the current state, and generate actions. Although this paradigm enables flexible task solving, its step-by-step online reasoning introduces substantial computational overhead during execution. A recent analysis of Agent S2 shows that model inference for planning and reflection accounts for 75--94\% of total task latency \cite{abhyankar2025osworldgold}. Consequently, under this paradigm, even previously solved or highly similar tasks require repeated step-by-step reasoning, incurring substantial latency and token consumption that hinder the practical deployment of mobile GUI agents.

To alleviate this overhead, several approaches have been explored. Memory-augmented GUI agents reuse historical interaction trajectories as contextual guidance for MLLM reasoning \cite{lee2024exploreselectderiverecall,hao2026llm,guo2026agent,wang2026skillx,li2026curiosity}. Although effective, these methods still require repeated MLLM invocation for online perception and action generation. More recently, skill-based approaches have emerged as compact and structured representations of reusable experience, encapsulating task-specific knowledge and procedures to guide LLM-based agents during decision making. Rather than directly controlling execution, these skills typically serve as reasoning-time guidance, requiring models to interpret the provided knowledge, adapt it to the current context, and generate corresponding actions online. Beyond reasoning-oriented experience reuse, recent studies explore the transformation of interaction trajectories into executable artifacts \cite{tan2025cradle,liu2025trainingenablingselfevolutionagents,wen2025autodroid,zhong2026actionenginereactiveprogrammaticgui,chen2026skilldroidcompileoncereuse}. However, balancing execution flexibility with minimal runtime model involvement remains a challenge.

To address this challenge, we propose \textbf{ExecDroid}, a device-cloud collaborative framework that compiles interaction trajectories into reusable \textbf{Agentic Execution Programs (AEPs)} for efficient and adaptive mobile automation. Each AEP is an executable abstraction that captures the GUI interaction logic through structured control flows, parameterized operations, and state constraints. ExecDroid establishes a continuous lifecycle of retrieval, deliberation, asynchronous internalization, reflexive execution, and evolution. Upon receiving a task, ExecDroid retrieves and instantiates a suitable AEP if available. Otherwise, a cloud-side MLLM performs deliberative reasoning to generate interaction trajectories, which are asynchronously internalized into new AEPs without interrupting ongoing execution. The reflexive executor runs instantiated AEPs on-device through state-aware observation and action execution, avoiding repeated cloud-side reasoning. Runtime feedback, including execution states and errors, is leveraged for correction and AEP recompilation, enabling continual AEP refinement for subsequent reuse.

We evaluate ExecDroid on the widely used AndroidWorld benchmark. Experimental results demonstrate competitive task success rates, with AEP reuse reducing task completion latency by over 83\% and token consumption by over 99\% compared with the ReAct-based DroidRun.

Our contributions are summarized as follows:

\begin{itemize}

    \item We propose \textbf{ExecDroid}, a device-cloud collaborative framework that shifts repeated cloud-side reasoning to lightweight on-device execution, alleviating the efficiency bottleneck of GUI agents.

    \item We propose an asynchronous internalization mechanism that compiles interaction trajectories into reusable AEPs, transforming previously acquired experience into executable programs with structured control flows, parameterized operations, and state constraints.

    \item We design a reflexive execution engine that enables state-aware closed-loop execution through runtime observation, together with an error-driven recompilation mechanism for failure recovery and continual AEP evolution.

    \item We implement ExecDroid and evaluate it on the AndroidWorld benchmark, achieving competitive success rates while reducing latency by over 83\% and token consumption by over 99\% during AEP reuse compared with the ReAct-based DroidRun.

\end{itemize}

\section{Related Work}

\subsection{Mobile GUI Agents and Agent Architectures}

Recent advances in Multimodal Large Language Models (MLLMs) have driven the evolution of mobile GUI agents from single-agent architectures for step-by-step reasoning \cite{zhang2025appagent,wang2024mobileagent,NEURIPS2024_0520537b,li2025appagentv2advancedagent,cheng2024seeclick}, to multi-agent systems that separate perception, planning, and execution \cite{zhang2024mobileexpertsdynamictoolenabledagent,ye2025mobileagentv3fundamentalagentsgui,xu2026mobileagentv35multiplatformfundamentalgui,wang2025mobileagente,liu2024autoglmautonomousfoundationagents,qin2025uitarspioneeringautomatedgui}, and more recently to device-cloud collaborative architectures \cite{yang2025aria,yi2026ecoagent,dai2026advancingmobileguiagents,lai2025androidgen}. However, these architectures still rely heavily on online reasoning, motivating approaches that reuse acquired experience beyond repeated decision making.

\subsection{Experience Augmentation for Agent Reasoning}

Experience augmentation leverages previous interactions and acquired knowledge to improve agent decision making. Early methods reuse successful trajectories as contextual guidance for LLM reasoning \cite{lee2024exploreselectderiverecall,xu2026mem,wang2024agentworkflowmemory,li2025memosoperatingmemoryaugmentedgeneration}, while subsequent approaches organize historical experience into structured knowledge, such as documents, graphs and memory structures, for efficient retrieval and reuse \cite{li2026curiosity,wen2024autodroid,hao2026llm,liu2025trainingenablingselfevolutionagents,guo2026agent}. More recent approaches further abstract trajectories into reusable skills \cite{wang2026skillx}, providing compact and structured representations of previous experience for LLM-based agent decision making. However, many practical skills are authored or curated by humans and primarily serve as reasoning-time guidance, requiring LLMs to interpret the provided knowledge and make execution decisions online.

\subsection{Executable Representations for Agent Execution}

Inspired by the idea of code as a unified runtime representation for agents \cite{ning2026codeagentharness}, recent studies explore executable representations to reduce online reasoning overhead. Cradle \cite{tan2025cradle} extracts reusable fragments of fixed action sequences, while AutoDroid \cite{wen2025autodroid} employs fine-tuned models to generate executable programs. SkillDroid \cite{chen2026skilldroidcompileoncereuse} compiles interaction trajectories into parameterized action templates, supporting rule-based slot substitution, state verification, step skipping, and LLM fallback. However, its adaptation remains centered on predefined action sequences rather than explicit task-level control flows. ActionEngine \cite{zhong2026actionenginereactiveprogrammaticgui} constructs application-level state machine graphs (SMGs) through offline exploration and synthesizes executable programs for individual requests, with execution feedback primarily refining the underlying SMGs rather than persistent task-level programs. AgentProg \cite{tian2026agentprog} introduces semantic task programs with structured control flows and global belief states for long-horizon context management, but relies on online LLM reasoning for action generation and program counter updates. In contrast, ExecDroid compiles interaction trajectories into reusable task-level AEPs with structured control flows, parameters, and state constraints, enabling direct on-device execution without repeated MLLM reasoning.

\begin{figure*}[htbp]
    \centering
    \includegraphics[width=.8\textwidth]{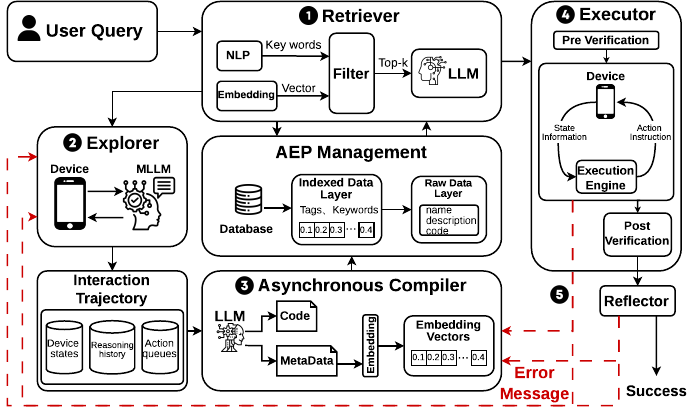}
    \caption{An overview of the ExecDroid framework. ExecDroid transforms interaction trajectories into state-aware AEPs through asynchronous internalization. The Retriever routes user query to either on-device reflexive execution with existing AEPs or cloud-side deliberation for novel tasks. Execution feedback drives recovery and continual AEP evolution.}
    \label{fig:execdroid}
\end{figure*}

\section{System Design}

\subsection{System Overview}

In this paper, we introduce ExecDroid, a device-cloud collaborative framework that internalizes interaction trajectories into AEPs for efficient mobile GUI automation. By shifting repeated cloud-based deliberation to local reflexive execution, ExecDroid enables low-latency on-device automation with continual evolution through asynchronous internalization. Figure~\ref{fig:execdroid} illustrates the workflow of ExecDroid. Given a user request, the \emph{Retriever} first checks whether an AEP is available (\circled{1}). If not, \emph{Explorer} performs deliberative reasoning to solve the task and record interaction trajectories (\circled{2}). These trajectories are asynchronously internalized by the \emph{Asynchronous Compiler}, transforming them into AEPs that are indexed in the AEP library without interrupting user operations (\circled{3}). For future requests, the matched AEP is executed by the state-aware on-device \emph{Reflexive Executor}, avoiding repeated cloud inference (\circled{4}). When execution failures or unsuccessful outcomes are detected, the context is transferred to \emph{Explorer} for corrective reasoning, and the corrected trajectories are internalized asynchronously to update the AEPs for continual evolution (\circled{5}).

\subsection{Retriever-Guided Task Routing}

Given a user query \(q\), ExecDroid first determines whether the task can be solved through previously internalized experience. The \emph{Retriever} adopts a hierarchical strategy. It first performs symbolic matching using key entities to efficiently filter candidate programs. The task query is then used for semantic retrieval and fine-grained ranking. Finally, an LLM-based selector identifies a suitable AEP from the Library \(\mathcal{L}\) and extracts the parameters required for execution:
\[
    \mathcal{S}(q,\mathcal{L})
    \in \{(\Pi^*,\theta^*),\bot\},
\]
where $\Pi^*$ denotes the retrieved AEP, $\theta^*$ represents the instantiated task-specific parameters, and $\bot$ indicates that no suitable AEP is found.

If a suitable AEP is retrieved, the instantiated AEP is routed to the Reflexive Executor. Otherwise, ExecDroid activates the Explorer to solve the task and asynchronously internalizes new experiences.

\subsection{Deliberation and Trajectory Generation}

When no suitable AEP exists, ExecDroid activates the cloud-side \emph{Explorer} to solve the task. Powered by MLLMs, the Explorer follows the ReAct paradigm, iteratively performing perception, reasoning, and interaction to complete the task. Although this process incurs repeated model invocation overhead, it enables flexible task solving and generates interaction trajectories \(\tau\), which are accumulated as historical experiences for subsequent internalization. These trajectories are locally collected, organized, and maintained in a structured repository, allowing efficient management and subsequent compilation into AEPs.

\[
\tau = \left(q,(o_t,g_t,a_t)_{t=1}^{T}\right),
\]
where \(q\) denotes the task query, \(o_t=\langle v_t,u_t\rangle\) represents the GUI observation consisting of screenshot \(v_t\) and structured UI information \(u_t\), \(g_t\) denotes the execution objective at step \(t\), \(a_t\) represents the corresponding GUI action, and \(T\) is the trajectory length.

\begin{algorithm}[t]
\SetAlgoLined

\KwIn{Target date $date$, target time $time$}
\KwOut{Event titles at the specified time}

$(year, month, day) \leftarrow ParseDate(date)$\;
$targetTime \leftarrow NormalizeTime(time)$\;
$eventTitles \leftarrow \emptyset$\;

LaunchApplication(\textit{Simple Calendar Pro})\;
NavigateToDate($year, month, day$)\;

$finished \leftarrow false$\;

\While{\textbf{not} $finished$}{

    $state \leftarrow Observe()$\;

    $events \leftarrow ExtractEvents(state)$\;

    \ForEach{$e \in events$}{
        \If{$MatchTime(e.time, targetTime)$}{
            $eventTitles \leftarrow eventTitles \cup \{e.title\}$\;
        }
    }

    \eIf{NeedMoreObservation($state$)}{
        LocalExploration()\; 
    }{
        $finished \leftarrow true$\;
    }
}

\Return Format($eventTitles$)\;

\caption{An Illustrative AEP for Calendar Event Retrieval}
\label{alg:aep_calendar_time}
\end{algorithm}

\subsection{Asynchronous AEP Internalization}

The interaction trajectories generated by the \emph{Explorer} contain rich execution knowledge. While memory- and skill-based approaches primarily reuse such knowledge for online MLLM reasoning, executable reuse approaches differ in the execution logic they encode and the model involvement required at runtime.

ExecDroid introduces AEP, an executable abstraction produced by asynchronous internalization, which transforms successful interaction trajectories into reusable GUI automation programs. Unlike trajectory replay, which only reproduces fixed actions, AEPs capture task semantics, control flows, and execution constraints. As illustrated in Algorithm~\ref{alg:aep_calendar_time}, AEPs encode sequential operations, conditional branches, iterative loops, parameter handling, and state verification, allowing adaptive execution in dynamic GUI environments.

\begin{figure}[t]
    \centering
    \includegraphics[width=\linewidth]{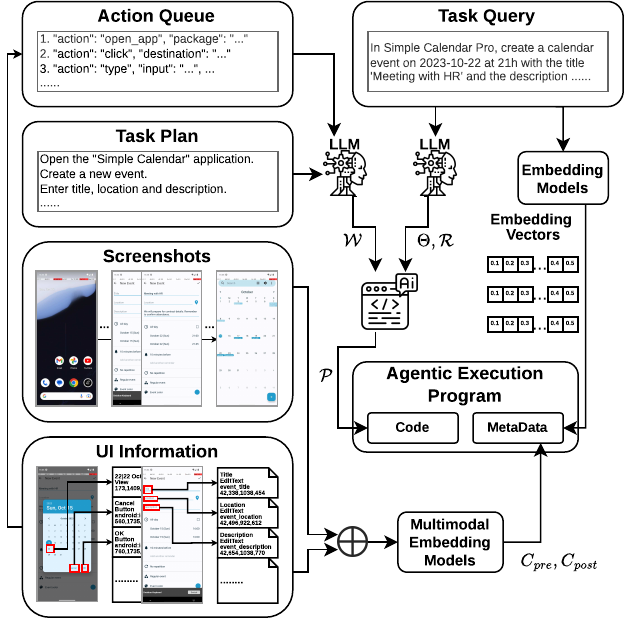}
    \caption{Asynchronous internalization in ExecDroid, where interaction trajectories are compiled in the background and transformed into AEPs without interrupting ongoing user operations.}
    \label{fig:compiler}
\end{figure}

To enable continuous internalization of acquired experiences, ExecDroid designs an \emph{Asynchronous Compiler} that transforms interaction trajectories into executable programs. Unlike skill-based experience representations that provide reusable knowledge for LLM-based reasoning, the asynchronous compiler transforms acquired experience into executable AEPs whose execution semantics are directly governed by the on-device executor. As illustrated in Figure~\ref{fig:compiler}, given a trajectory \(\tau\) containing task queries, action sequences, execution plans, screenshots, and UI information, the compiler extracts reusable execution knowledge rather than preserving a fixed action trace. Specifically, the compiler derives parameter specifications \(\Theta\) and return values \(R\) from task-related inputs and outputs, while the GUI states before and after execution are analyzed to derive preconditions \(C_{\mathrm{pre}}\) and postconditions \(C_{\mathrm{post}}\). Based on these specifications, the compiler synthesizes an executable workflow program \(\mathcal{P}\). The internalization process is formally defined as
\[
\Pi_i=\mathcal{I}(\tau)
=
(\mathcal{P},\Theta,R,C_{\mathrm{pre}},C_{\mathrm{post}}),
\]
where \(\mathcal{I}\) denotes the asynchronous internalization operator.

The synthesized program \(\mathcal{P}\) reorganizes primitive GUI actions into structured control flows, including sequential operations, conditional branches, and iterative loops. Therefore, the original trajectory is transformed from a static action sequence into a reusable, executable program with parameter instantiation and outcome verification capabilities. Finally, the generated AEP \(\Pi_i\) is stored in the AEP Library \(\mathcal{L}\) for future execution.

\begin{figure*}[t]
    \centering
    \includegraphics[width=.85\textwidth]{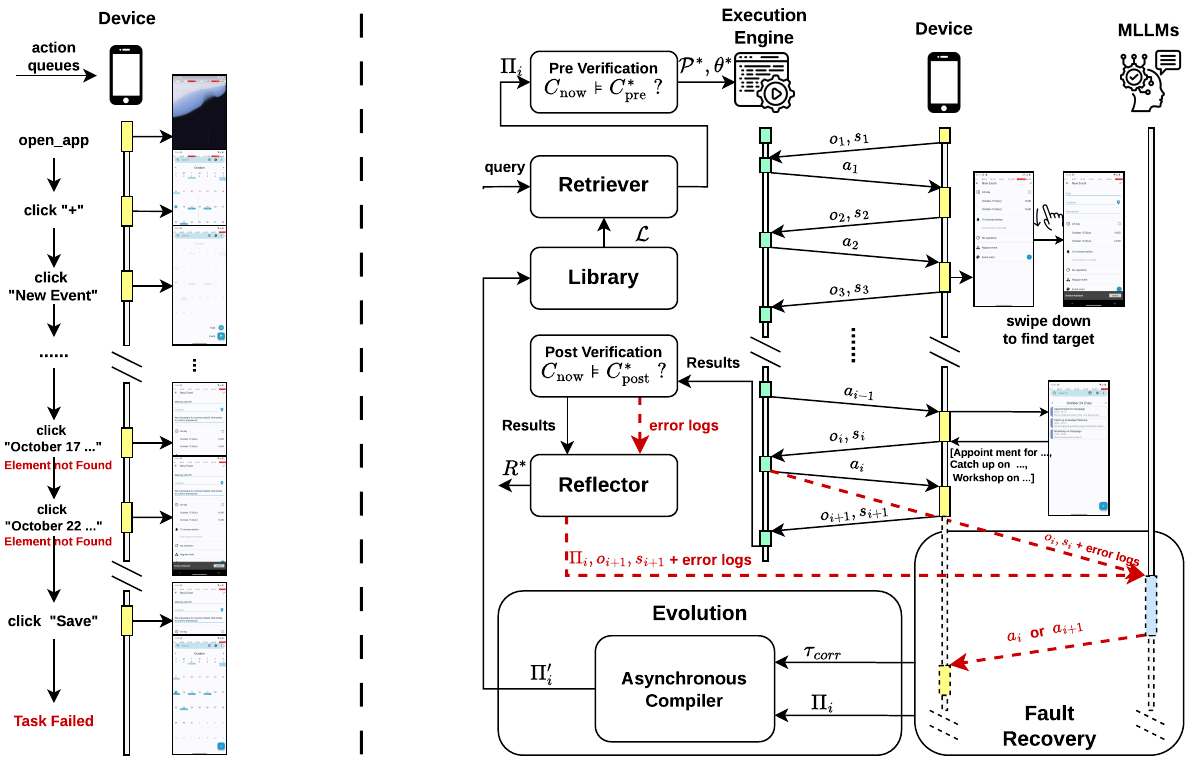}
    \caption{Comparison between traditional open-loop procedure replay (left) and state-aware reflexive execution in ExecDroid (right). Traditional replay follows fixed action sequences without runtime feedback, while reflexive execution performs closed-loop observe–execute cycles with state verification and error-driven recovery to adapt to dynamic mobile environments.}
    \label{fig:execute}
\end{figure*}

\subsection{State-Aware Reflexive Execution of AEPs}

When a suitable AEP is retrieved from the AEP Library, ExecDroid activates it on the device for state-aware reflexive execution. As illustrated in Figure~\ref{fig:execute}, unlike open-loop procedure replay that blindly reproduces recorded actions, ExecDroid executes AEPs through continuous observation, state verification and adaptive interaction. By internalizing previously acquired execution knowledge into executable programs, the reflexive executor does not treat AEPs as contextual knowledge for online reasoning; instead, AEPs directly encode executable behaviors under runtime state constraints, enabling low-latency closed-loop interaction on the device. Therefore, AEPs shift the reusable experience from reasoning-time assistance to execution-time automation. This execution paradigm is analogous to human muscle memory, where acquired behaviors can be performed without repeated deliberations while remaining responsive to environmental feedback.

Given a retrieved AEP \(\Pi_i\) and instantiated parameters \(\theta^*\), the execution engine first checks whether the current state of the device satisfies the preconditions \(C_{\mathrm{pre}}^*\). This pre-verification ensures that execution starts from an appropriate interface state and prevents invalid operations caused by unexpected environmental variations. By validating execution conditions before action generation, the executor avoids blindly following fixed procedures and preserves the reliability of program execution.

After successful verification, the execution engine executes the program \(\mathcal{P}^*\). During execution, it maintains an internal execution state \(s_t\) and continuously interacts with the device through observe--execute cycles. At each step, the next operation is determined according to the program logic, the current GUI observation, and the execution state:
\[
a_t = \mathcal{E}(\mathcal{P}^*,\theta^*,o_t,s_t),
\]
where $\mathcal{E}$ denotes the reflexive execution operator, $o_t$ denotes the current GUI observation, and $s_t$ represents the internal execution state. The generated operation is translated into the corresponding GUI actions, including tapping, text input, and swiping. Unlike static replay, each execution step is conditioned on the current state of the interface, allowing the executor to dynamically select execution paths and handle runtime variations.

When the observed interface deviates from the expected state, the executor performs local exploration based on the control logic encoded in the AEP. For example, when a target element is temporarily unavailable due to scrolling or layout variations, the executor expands the local observation space through targeted exploration and updates the execution state based on newly acquired information. This closed-loop observe--execute process enables AEPs to combine the efficiency of program execution with the adaptability of interactive GUI agents, supporting low-latency execution under runtime state variations.

After completing all program operations, the executor performs post-verification by checking whether the final device state satisfies the postconditions $C_{\mathrm{post}}^*$. The Reflector further verifies the final task outcome. If execution succeeds, the result is returned; otherwise, the failure context is sent for subsequent recovery and evolution.

\subsection{Error-Driven Continual Evolution}

Mobile GUI environments are inherently dynamic, where application updates, interface modifications, and unexpected runtime variations may cause previously compiled AEPs to fail during execution. Instead of treating execution failures as isolated exceptions, ExecDroid regards them as evolution triggers that provide new execution knowledge to improve future reliability.

When an AEP fails, the Reflexive Executor does not simply terminate the task. Instead, it seamlessly transfers the execution context, including the current device state, GUI observations, execution history, and failure information, to the cloud-side Explorer. The Explorer resumes the deliberative reasoning from the failure point, completes the remaining task, and generates a corrective trajectory \(\tau_{\mathrm{corr}}\).

The compiler takes the failed AEP and the corrective trajectory as inputs for asynchronous recompilation:
\[
\Pi_i'=\mathcal{I}(\Pi_i,\tau_{\mathrm{corr}}).
\]

The updated AEP $\Pi_i'$ replaces the original AEP $\Pi_i$ in the AEP Library:
\[
    \mathcal{L} \leftarrow
    (\mathcal{L} \setminus \{\Pi_i\}) \cup \{\Pi_i'\}.
\]

This replacement mechanism enables ExecDroid to continually refine its AEPs through execution feedback and reuse the refined execution logic in subsequent tasks.

\section{Experiments}

\subsection{Benchmark}
 
We evaluate ExecDroid on AndroidWorld \cite{rawles2025androidworld}, a dynamic benchmark providing 116 task templates across 20 real-world Android applications. During testing, task-specific parameters are randomly initialized to generate diverse user queries, while deterministic system-state verification enables automated evaluation.

\subsection{Baselines}

We compare ExecDroid with five baselines covering different paradigms of mobile GUI automation and historical experience reuse. DroidRun represents conventional mobile GUI agents that follow the ReAct paradigm without prior experience \cite{mobilerun}. AMEM represents memory-augmented approaches that retrieve similar historical interaction trajectories as contextual guidance for subsequent MLLM reasoning \cite{xu2026mem}. CodexSkill follows the Codex Record \& Replay paradigm, which transforms interaction trajectories into reusable Skill.md files to guide subsequent MLLM reasoning and task execution \cite{openai_record_replay}.

Due to the unavailability of official implementations, we reproduce SkillDroid and ActionEngine following their original descriptions. SkillDroid abstracts interaction trajectories into parameterized templates, and our evaluation focuses on the independent execution capability of these templates under varying task parameters \cite{chen2026skilldroidcompileoncereuse}. For ActionEngine \cite{zhong2026actionenginereactiveprogrammaticgui}, each historical interaction trajectory is directly treated as a task-relevant subgraph, eliminating full SMG construction and online subgraph search overhead while retaining its per-request MLLM-based program generation and state-aware execution mechanisms.

To ensure a fair comparison, all methods that utilize historical experience are provided with the same set of successful interaction trajectories. ExecDroid compiles them into AEPs, while baseline methods transform the same data into their respective representations of reusable experience. The task parameters used for trajectory collection are disjoint from those randomly initialized by AndroidWorld during the evaluation, allowing us to assess the generalization capability of each method on previously unseen task instances.

\subsection{Experimental Settings}

\subsubsection{Execution Environment}

All experiments are conducted on an Android emulator configured with a Pixel 6 device profile and Android 13 (API Level 33). 
The emulator is allocated 4 CPU cores and 8 GB RAM to simulate a modern smartphone environment.

\subsubsection{Model Configuration}

The cloud-side MLLM is Qwen3.6-Plus accessed through API calls. To investigate the impact of model scale, we also deploy Qwen3-VL-8B and Qwen3-VL-2B locally on an NVIDIA L40 GPU as lightweight MLLM variants for evaluation.

\subsection{Evaluation Metrics}

We evaluate all methods using three metrics.

\begin{itemize}
\item \textbf{Success Rate}: The percentage of successfully completed tasks that measures task effectiveness.
\item \textbf{Execution Latency}: The average task execution time, excluding offline preparation and failure recovery.
\item \textbf{Token Consumption}: The average number of tokens consumed during task execution, excluding offline preparation and failure recovery.
\end{itemize}

\begin{table}[tbp]
    \centering
    \small
    \begin{tabular}{l l c}
        \hline
        \textbf{Method} & \textbf{Paradigm} & \textbf{SR (\%)} \\
        \hline
        DroidRun & ReAct-based & 91.4 \\
        AMEM & Memory-Augmented ReAct & 87.9 \\
        CodexSkill & Skill-Augmented ReAct & 89.7 \\
        SkillDroid & Template Execution & 39.7 \\
        ActionEngine & Program Generation & 81.9 \\
        \hline
        ExecDroid & Reflexive Execution & 88.8 \\
        \hline
    \end{tabular}
    \caption{Task success rates on AndroidWorld.}
    \label{tab:success_rate}
\end{table}

\subsection{Evaluation}

\begin{figure}[t]
    \centering
    \includegraphics[width=\linewidth]{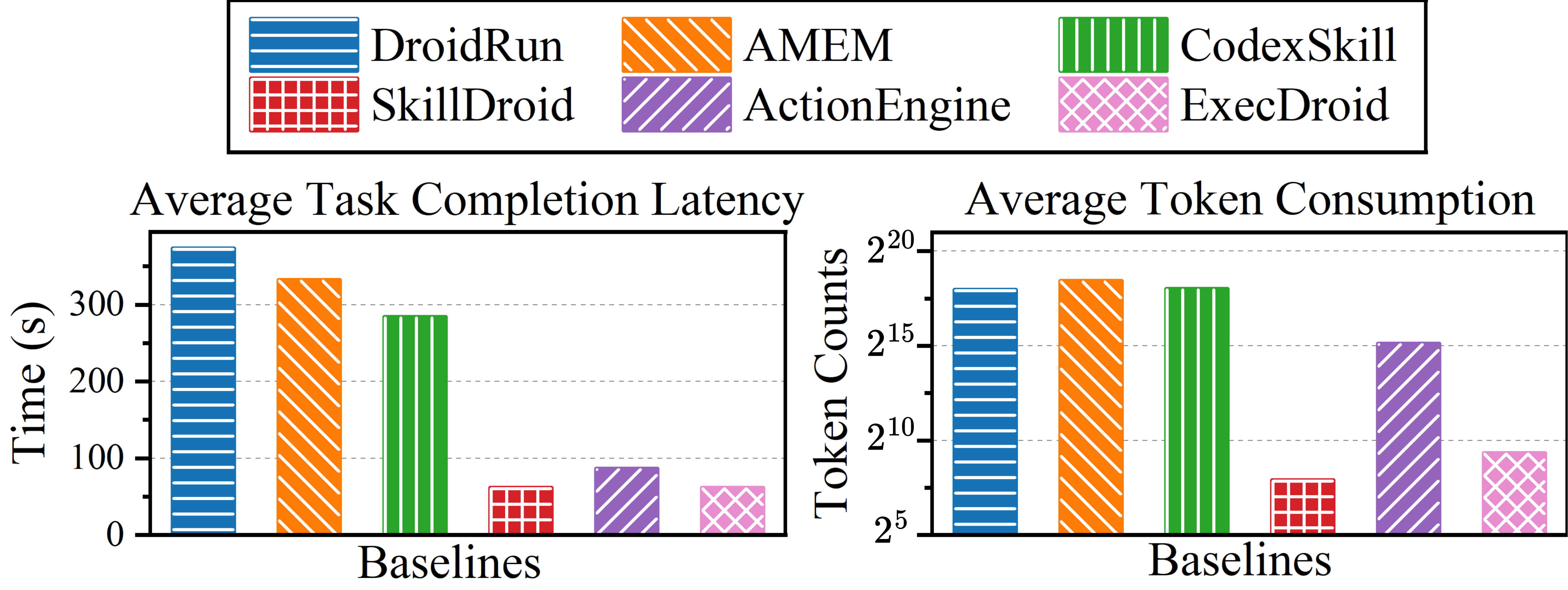}
    \caption{Comparison of execution efficiency among baselines on AndroidWorld.}
    \label{fig:efficiency}
\end{figure}

\begin{figure}[ht]
    \centering
    \includegraphics[width=.9\linewidth]{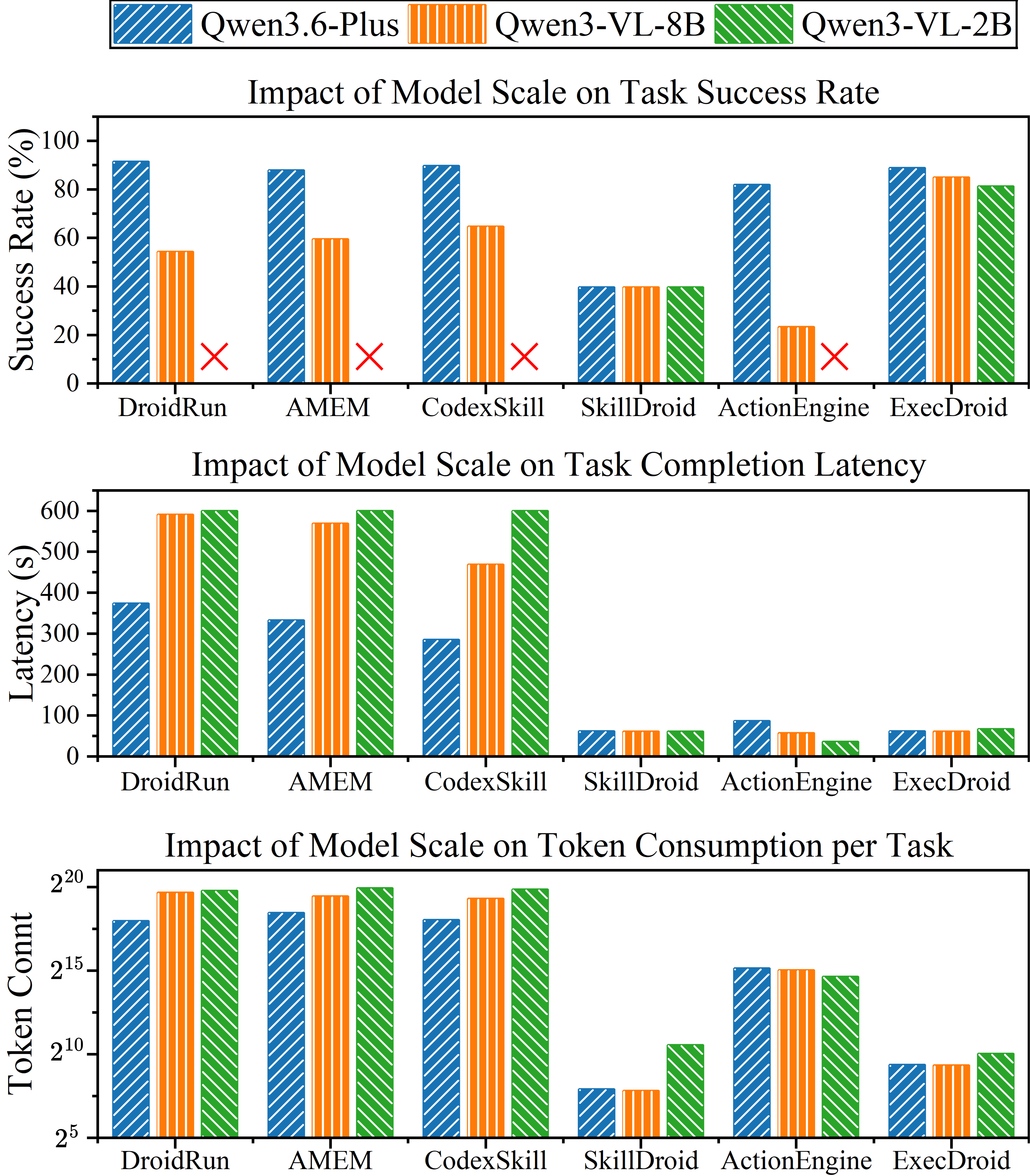}
    \caption{Impact of model scale on task success rate, latency and token consumption. Red crosses indicate no task success.}
    \label{fig:model}
\end{figure}

\subsubsection{Evaluation on Task Success Rate}

Table~\ref{tab:success_rate} presents the task success rate (SR) comparison between ExecDroid and mobile GUI automation approaches on the AndroidWorld benchmark. ReAct-based approaches achieve strong performance by leveraging MLLMs for perception, reasoning, and action generation, with DroidRun reaching the highest SR of 91.4\%. Memory-Augmented ReAct and Skill-Augmented ReAct approaches, including AMEM and CodexSkill, achieve SRs of 87.9\% and 89.7\%, respectively. SkillDroid achieves 39.7\% SR under template-only execution, while ActionEngine achieves 81.9\% by generating task-level programs from task-relevant subgraphs and leveraging runtime state feedback. In comparison, ExecDroid achieves an SR of 88.8\%, outperforming most approaches while approaching state-of-the-art ReAct-based agents. This comparable performance is enabled by asynchronously internalizing successful interaction trajectories into AEPs and executing them through reflexive execution.

\subsubsection{Evaluation on Efficiency}

Figure~\ref{fig:efficiency} compares the latency and token consumption across different methods. ReAct-based approaches incur substantial overhead due to repeated MLLM-based perception, reasoning, and action generation. Although AMEM and CodexSkill leverage historical experience to aid decision making, they still require repeated MLLM reasoning. SkillDroid reduces overhead through parameterized template execution, while ActionEngine reduces planning cost through reusable state machine graphs but still incurs MLLM-based program generation overhead. In contrast, ExecDroid reduces latency by over 83\% and token consumption by over 99\% compared with DroidRun, and by 28.7\% and 98.2\%, respectively, compared with ActionEngine. ExecDroid's reuse cost includes AEP retrieval, instantiation, and reflexive execution.

\subsection{Model Scale Analysis}

Figure~\ref{fig:model} evaluates the impact of model scale on different mobile GUI automation approaches using Qwen3.6-Plus, Qwen3-VL-8B and Qwen3-VL-2B. As the size of the model decreases, DroidRun suffers a noticeable performance degradation, demonstrating its dependence on MLLM perception and reasoning. AMEM and CodexSkill partially alleviate this issue through memories and skills, but still require online MLLM inference during execution, making them sensitive to model scale. SkillDroid is constrained by predefined procedures with limited adaptability, while ActionEngine improves robustness through state-aware execution but remains affected by its MLLM-based program generation stage. In contrast, ExecDroid maintains competitive success rates, decreasing from 88.8\% to 81.3\% across model scales, while its latency and token consumption remain nearly unchanged, as model inference during AEP reuse is limited to retrieval and instantiation.

\subsection{Ablation Study}

To evaluate the contribution of each component in ExecDroid, we conduct an ablation study by progressively removing error-driven continual evolution, reflexive execution, and asynchronous internalization. As shown in Table~\ref{tab:ablation}, the complete ExecDroid achieves the highest overall SR of 88.8\%. Removing error-driven continual evolution reduces the SR to 79.3\%, with greater degradation on hard tasks, demonstrating the importance of failure-driven refinement for complex scenarios. Further removing reflexive execution reduces the SR to 54.3\%, highlighting the necessity of state awareness, verification, and local adaptation for robust AEP execution. Finally, removing all components degrades ExecDroid to an open-loop trajectory replay, resulting in only 14.7\% SR, especially on medium and hard tasks, due to the lack of runtime feedback and adaptive execution. These results demonstrate the complementary benefits of asynchronous internalization for AEP construction, reflexive execution for state-aware adaptation, and error-driven continual evolution for failure-driven refinement.

\begin{table}[t]
    \centering
    \small
    \setlength{\tabcolsep}{2.2pt}
    \begin{tabular}{@{}ccc rrrr@{}}
        \hline
        \multicolumn{3}{c}{\textbf{Ablation Setting}} &
        \multicolumn{4}{c}{\textbf{SR (\%)}} \\
        \cline{1-3}\cline{4-7}
        \shortstack{Async.\\Compiler} &
        \shortstack{Reflexive\\Executor} &
        \shortstack{Error-driven\\Evolution} &
        \raisebox{5pt}{Easy} &
        \raisebox{5pt}{Medium} &
        \raisebox{5pt}{Hard} &
        \raisebox{5pt}{Overall} \\
        \hline
        $\checkmark$ & $\checkmark$ & $\checkmark$ & 93.44 & 80.56 & 89.50 & 88.8 \\
        $\checkmark$ & $\checkmark$ & $\times$ & 85.25 & 75.00 & 68.42 & 79.3 \\
        $\checkmark$ & $\times$ & $\times$ & 63.90 & 50.00 & 31.58 & 54.3 \\
        $\times$ & $\times$ & $\times$ & 27.90 & 0.00 & 0.00 & 14.7 \\
        \hline
    \end{tabular}
    \caption{Ablation study of ExecDroid components.}
    \label{tab:ablation}
\end{table}

\section{Conclusion}

In this paper, we present ExecDroid, a device-cloud collaborative framework for efficient mobile GUI automation through asynchronous internalization, reflexive execution, and error-driven continual evolution. By compiling interaction trajectories into reusable AEPs, ExecDroid enables state-aware on-device execution without repeated MLLM reasoning. Experiments on AndroidWorld demonstrate competitive success rates, with AEP reuse reducing latency by over 83\% and token consumption by over 99\% compared with the ReAct-based DroidRun. Future work will explore compositional and lifelong mobile automation, where LLMs focus on high-level task planning, composed AEPs handle low-level GUI execution, and the AEP library evolves to support unseen tasks and dynamic GUI environments.

\bibliography{reference}

\clearpage
\appendix
\setcounter{secnumdepth}{2}
\section{Problem Formulation}

\subsection{GUI Automation Formulation}
Mobile GUI automation can be modeled as a partially observable decision process conditioned on a task query $q$:
\[
\mathcal{M}_q =
\langle \mathcal{X}, \mathcal{A}, \mathcal{Z},
\mathcal{T}, \mathcal{O}, G_q \rangle,
\]
where $\mathcal{X}$, $\mathcal{A}$, and $\mathcal{Z}$ denote the latent device state space, GUI action space, and observation space, respectively. $\mathcal{T}$ and $\mathcal{O}$ denote the state transition and observation functions, and $G_q$ is the task success predicate.

At each step $t$, the agent receives a GUI observation $o_t=\langle v_t,u_t\rangle$, consisting of screenshot $v_t$ and structured UI information $u_t$. Given the task query and interaction history $h_{t-1}$, the execution process follows
\begin{align*}
o_t &\sim \mathcal{O}(\cdot\mid x_t),\\
a_t &\sim \pi(\cdot\mid q,o_t,h_{t-1}),\\
x_{t+1} &\sim \mathcal{T}(\cdot\mid x_t,a_t),
\end{align*}
where $x_t\in\mathcal{X}$ denotes the latent device state before step $t$, $a_t\in\mathcal{A}$, $o_t\in\mathcal{Z}$, and $\pi$ denotes the execution policy. An execution of length $T$ is successful if $G_q(x_{T+1},r)=1$, where $r$ denotes the returned result, if required by the task.

Consider a sequence of task queries $(q_1,\ldots,q_N)$ of the same task type, potentially with different task-specific parameters. Let $C_j(\pi)$ denote the cumulative cost of processing the $j$-th query under policy $\pi$, including latency, token consumption, and other execution-related overheads. The policy may reuse and refine experience acquired from previous executions.

The objective of efficient GUI automation for recurring tasks can be formulated as
\begin{align*}
\min_{\pi}\quad
&\sum_{j=1}^{N}C_j(\pi)\\
\mathrm{s.t.}\quad
&G_{q_j}(x_{T_j+1}^{(j)},r_j)=1,\\
&j=1,\ldots,N,
\end{align*}
where $T_j$, $x_{T_j+1}^{(j)}$, and $r_j$ denote the execution length, final device state, and returned result of the $j$-th query, respectively. The cumulative cost accounts for exploration, compilation, execution, and recovery whenever incurred. This formulation captures the objective of reducing long-term execution costs through experience reuse while satisfying individual task requirements.

\subsection{Online Reasoning Cost}
Under the ReAct paradigm, the execution policy is implemented through step-by-step model reasoning. The Explorer generates an execution objective $g_t$ and the corresponding GUI action $a_t$ at each step:
\[
(g_t,a_t)=\pi_E(q,o_t,h_{t-1}).
\]
This produces the interaction trajectory defined in the main paper:
\[
\tau=\left(q,(o_t,g_t,a_t)_{t=1}^{T}\right).
\]

For a successful execution, the cumulative online cost is
\[
C_{\mathrm{ReAct}}=
\sum_{t=1}^{T}
(C_{\mathrm{infer},t}+C_{\mathrm{exec},t})
+C_{\mathrm{other}},
\]
where $C_{\mathrm{infer},t}$ denotes the model inference cost at step $t$, $C_{\mathrm{exec},t}$ denotes the GUI interaction cost, and $C_{\mathrm{other}}$ accounts for the remaining execution-stage overhead. Repeated execution of similar tasks incurs repeated model inference costs.

\subsection{Reusable Program Execution}
ExecDroid implements the execution policy through AEPs compiled from successful interaction trajectories:
\[
\Pi_i=\mathcal{I}(\tau).
\]
For a recurring task query $q$, successful retrieval and parameter instantiation yield
\[
(\Pi^*,\theta^*)=\mathcal{S}(q,\mathcal{L}).
\]

Given the retrieved AEP and instantiated parameters, the Reflexive Executor determines each operation according to the program logic, runtime observation, and internal execution state:
\[
a_t=\mathcal{E}(\mathcal{P}^*,\theta^*,o_t,s_t),
\]
where $\mathcal{P}^*$ is the executable workflow program of $\Pi^*$ and $s_t$ is the internal execution state. Unlike online reasoning, this process does not require model-based action selection at each step.

The cumulative cost of a successful reuse is
\begin{align*}
C_{\mathrm{AEP}}={}&C_{\mathrm{ret}}+C_{\mathrm{inst}}\\
&+\sum_{t=1}^{T'}
(C_{\mathrm{local},t}+C_{\mathrm{exec},t})\\
&+C_{\mathrm{other}},
\end{align*}
where $C_{\mathrm{ret}}$ and $C_{\mathrm{inst}}$ denote retrieval and parameter instantiation costs, respectively, and $T'$ is the length of the new execution. Local costs $C_{\mathrm{local},t}$ include program interpretation and state observation not already counted in action execution $C_{\mathrm{exec},t}$. The remaining overhead includes verification costs not accounted for in the preceding terms.

By replacing repeated model-based action selection with local program execution, AEP reuse reduces inference overhead while retaining runtime adaptation. The resulting cost savings across recurring tasks can amortize the initial exploration and compilation costs, as well as the additional costs of failure recovery and recompilation. The detailed lifecycle cost and amortization analysis is presented in Appendix~\ref{app:lifecycle}.

\section{Implementation Details}
\label{app:implementation}
\subsection{AEP Representation}
The implementation stores a workflow AEP as metadata, screen conditions, and a Python generator script. Table~\ref{tab:aep_schema} maps the formal AEP representation in the main paper to the corresponding artifacts. Additional metadata includes the task description, application identifiers, tags, and action examples for indexing and reuse.
\begin{table}[t]
\centering\small
\begin{tabular}{lp{0.65\columnwidth}}
\toprule
Component & Implementation \\
\midrule
$\mathcal{P}$ & Python script referenced by \texttt{script\_path} \\
$\Theta$ & \texttt{parameters} in \texttt{aep.json} \\
$R$ & \texttt{returns\_value} in \texttt{aep.json} \\
$C_{\mathrm{pre}}$ & \texttt{precondition} in \texttt{condition.json} \\
$C_{\mathrm{post}}$ & \texttt{postcondition} in \texttt{condition.json} \\
\bottomrule
\end{tabular}
\caption{Mapping of the formal AEP components to stored artifacts in the accompanying implementation.}
\label{tab:aep_schema}
\end{table}
The workflow generator derives preconditions and postconditions from the recorded application states at the trajectory boundaries, separately from model-based metadata and script generation. Each screen condition describes the application, activity, screen dimensions, and structured UI elements.

\subsection{Reflexive Execution and Runtime Observation}
Each AEP is implemented as a Python generator that yields structured GUI actions to the Reflexive Executor. After resolving and executing an action, the executor returns its execution status, error information, action summary, and observation value through the generator's \texttt{send} interface. The AEP uses runtime feedback to determine subsequent operations through its encoded control flow.

Rather than relying on fixed element positions or indices recorded in the original trajectory, the executor dynamically locates target elements in the accessibility tree using resource identifiers, widget classes, and textual content. Semantic text matching is supported by a lightweight local embedding model with cached embeddings. Read operations can extract values from multiple matching elements, enabling state-dependent control flow and parameterized interactions.

The executor maintains and refreshes UI observations and supports bounded retries. When target elements are not immediately observable, the AEP can perform local exploration, such as scrolling and repeated observation, according to its encoded control logic. These mechanisms enable local adaptation without repeated MLLM reasoning.

\subsection{State Verification and Reflection}
The executor checks preconditions and postconditions when present, matching application and activity identifiers and comparing UI states with a default similarity threshold of 0.7. These checks verify screen conditions rather than semantic task completion. In our AndroidWorld evaluation, the benchmark's task-specific verifier (\texttt{is\_successful}) serves as the Reflector for final outcome verification.

\subsection{Error-Driven Continual Evolution}
Execution failures or unsuccessful task outcomes can trigger cloud-side recovery. Successful corrective trajectories provide new evidence for refining the existing AEP's metadata and execution logic. The refined AEP is stored in the library for subsequent reuse, enabling persistent failure-driven improvement.

\section{Case Studies}
\label{app:cases}

The following cases illustrate parameterized cross-application automation and state-dependent interaction in AndroidWorld. The listings are simplified excerpts of the supplied workflow AEPs, with UI identifiers, action dictionaries, and helper code abbreviated for readability; they are not standalone scripts. Final task success is determined by the AndroidWorld verifier.

\subsection{Recipe Import Across Applications}

\begin{figure*}[!t]
    \centering
    \begin{subfigure}{\textwidth}
        \centering
        \includegraphics[width=.9\textwidth]{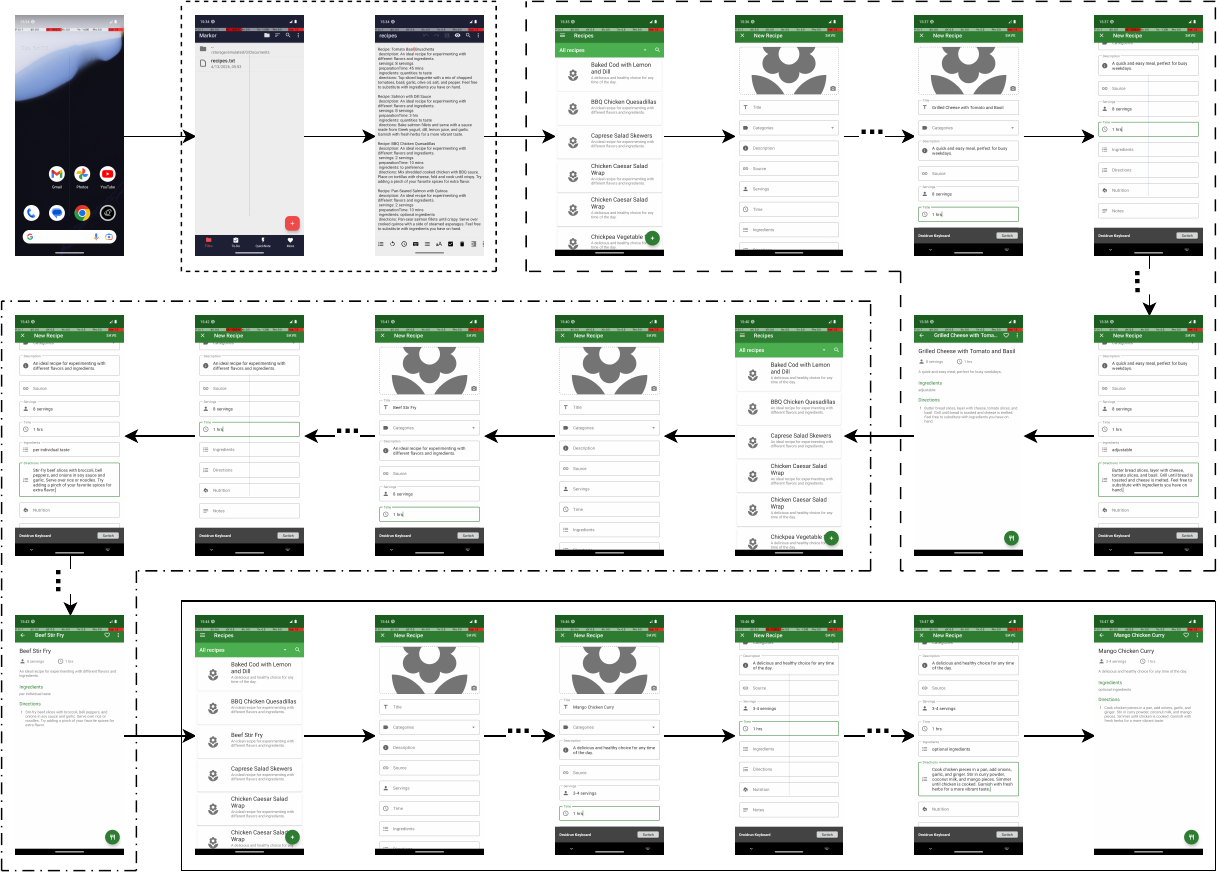}
        \caption{RecipeAddMultipleRecipesFromMarkor2.}
        \label{fig:case1}
    \end{subfigure}
    \hfill
    \begin{subfigure}{\textwidth}
        \centering
        \includegraphics[width=\textwidth]{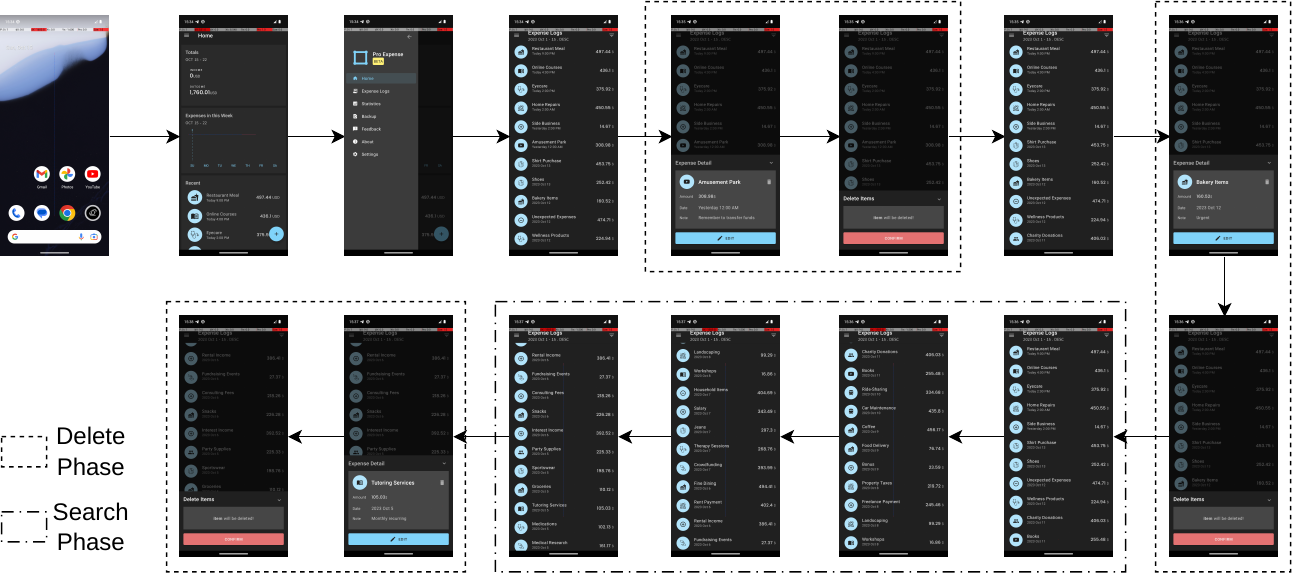}
        \caption{ExpenseDeleteMultiple2.}
        \label{fig:case2}
    \end{subfigure}

    \caption{
    AEP execution cases from the AndroidWorld benchmark.
    (a) The compiled AEP performs parameterized recipe transfer across Markor and Broccoli.
    (b) The compiled AEP searches and deletes specified expenses in Pro Expense.
    }
    \label{fig:case_examples}
\end{figure*}

\begin{figure}[t]
    \centering
    \begin{lstlisting}
# Read recipe content from Markor
result = yield {
    'action_type': 'read',
    'target': 'Markor document'
}

if result["success"]:
    content = result["value"]

# Parse recipes with preparation time constraint
content = "\n".join(content)
recipes = parse_recipes(content, preparation_time)
    \end{lstlisting}
    \caption{AEP execution case for reading and parsing recipes from Markor in the AndroidWorld task ``RecipeAddMultipleRecipesFromMarkor2''.}
    \label{fig:case1_code1}
\end{figure}

\begin{figure}[t]
    \centering
    \begin{lstlisting}
# Add each recipe to the Broccoli app
for recipe in recipes:
    # Create a new recipe
    yield {
        'action_type': 'click',
        'target': 'New Recipe'
    }
    # Fill recipe fields
    for field in ['title', 'description', 'servings',
                  'preparation_time']:
        yield {
            'action_type': 'type',
            'field': field,
            'value': recipe.get(field, '')
        }
    # Reveal hidden fields
    yield {
        'action_type': 'swipe',
        'direction': 'down'
    }
    # Fill fields revealed by scrolling
    for field in ['ingredients', 'directions']:
        yield {
            'action_type': 'type',
            'field': field,
            'value': recipe.get(field, '')
        }
    # Save recipe
    yield {
        'action_type': 'click',
        'target': 'SAVE'
    }
    # Return to recipe list
    yield {
        'action_type': 'click',
        'target': 'Navigate up'
    }
    \end{lstlisting}
    \caption{AEP execution case for creating multiple recipe entries in the Broccoli application for the AndroidWorld task ``RecipeAddMultipleRecipesFromMarkor2''.}
    \label{fig:case1_code2}
\end{figure}

\begin{figure}[!t]
    \centering
    \small
    \begin{lstlisting}
# Delete target expenses
for expense_name in expense_names:
    swipe_count = 0
    found = False
    while not found and swipe_count < 10:
        # Read visible expenses
        response = yield {
            'action_type': 'read',
            'target': 'expense list'
        }
        if response.get('success'):
            expense_titles = response.get('value', [])
            if expense_name in expense_titles:
                # Delete the target expense
                yield {
                    'action_type': 'click',
                    'target': expense_name
                }
                yield {
                    'action_type': 'click',
                    'target': 'delete'
                }
                yield {
                    'action_type': 'click',
                    'target': 'CONFIRM'
                }
                found = True
                break
        # Explore more expenses
        if not found:
            yield {
                'action_type': 'swipe',
                'direction': 'up'
            }
            swipe_count += 1
    # Return to the top of the list
    while swipe_count > 0:
        yield {
            'action_type': 'swipe',
            'direction': 'down'
        }
        swipe_count -= 1
    \end{lstlisting}
    \caption{AEP execution case for the AndroidWorld task ``ExpenseDeleteMultiple2''. 
    The compiled AEP searches for specified expenses in the Pro Expense application 
    and deletes them through parameterized operations and runtime observation.}
    \label{lst:aep-expense}
\end{figure}

In ``RecipeAddMultipleRecipesFromMarkor2'', the goal is to import recipes from ``recipes.txt'' in Markor into Broccoli subject to a preparation-time constraint (Figure~\ref{fig:case1}).

During Reflexive Execution, the AEP first reads the content of ``recipes.txt'' from Markor and parses the retrieved text into structured recipe records, as shown in Figure~\ref{fig:case1_code1}. The program joins the returned list of text values and filters parsed recipes according to the preparation-time constraint. The original excerpt assumes a successful read before using the extracted content; a failed read can instead result in a script error reported by the runtime. The required fields include the title, description, servings, preparation time, ingredients, and directions.

For each matched recipe, the instantiated AEP executes the recipe creation procedure in the Broccoli application using the extracted field values. As illustrated in Figure~\ref{fig:case1_code2}, the executor creates a new recipe entry, fills the parameterized input fields, performs scrolling to reveal hidden widgets when necessary, and saves the completed recipe. After issuing the save operation, the program returns to the recipe list and repeats the logic for the remaining recipes. The excerpt omits explicit per-action success checks; the runtime reports action status and handles execution errors, and the benchmark independently verifies the task outcome.

The same AEP can thus handle different recipe contents and preparation-time constraints without regenerating its execution logic.

\subsection{Expense Deletion with Dynamic List Search}

In ``ExpenseDeleteMultiple2'', the goal is to delete user-specified expenses from Pro Expense, including ``Bakery Items'', ``Tutoring Services'', and ``Amusement Park'' (Figure~\ref{fig:case2}).

The AEP parameterizes expense names and performs iterative search, conditional deletion, and list restoration (Figure~\ref{lst:aep-expense}).

During reflexive execution, the AEP first observes the current expense list and searches for the target expense. If the target item is not visible in the current GUI state, the executor performs local exploration through scrolling and continues searching. Once the target expense is located, the executor opens the expense detail view, triggers the deletion operation, and confirms the deletion dialog. The flag records that the target was found and the deletion branch was reached, not that deletion was independently verified. The supplied script bounds the search to ten iterations; it restores the list position and proceeds to the next target even if the current search is exhausted. Such incomplete executions are distinguishable from task success through the benchmark verifier.

Runtime observation and conditional execution thus replace fixed trajectory replay when searching the dynamic expense list.

\section{Additional Experimental Analysis}
\label{app:additional}\label{app:coverage}

\subsection{Latency Breakdown Analysis}
\begin{figure}[!t]
    \centering
    \includegraphics[width=\linewidth]{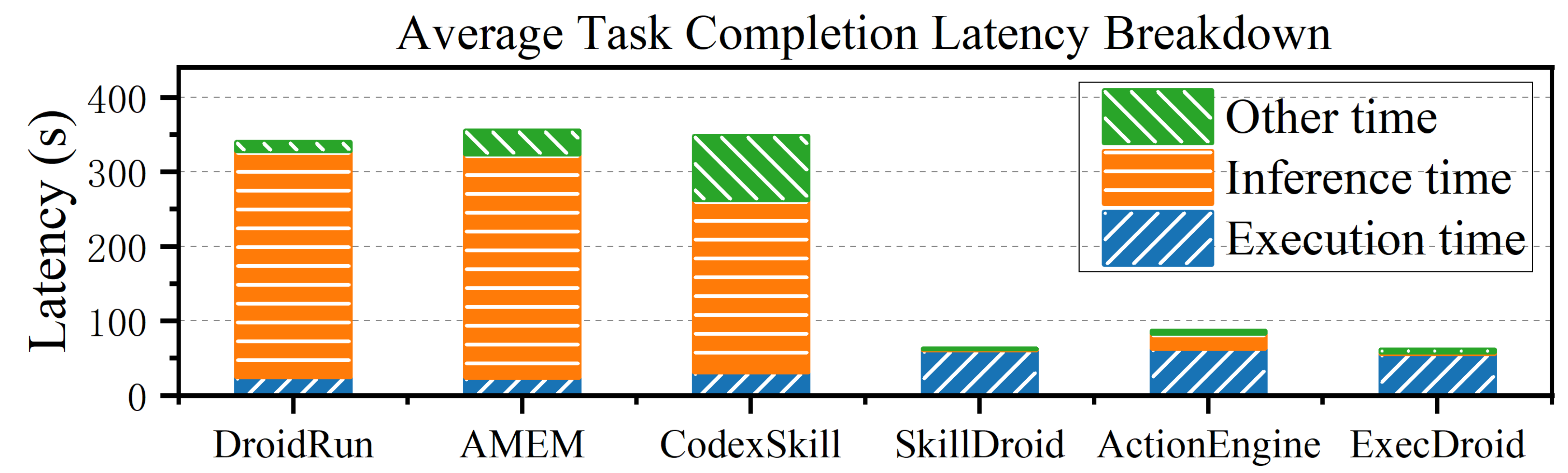}
    \caption{Latency breakdown of ExecDroid and baselines. The total latency is decomposed into execution time, inference time, and other overheads.}
    \label{fig:latency_breakdown}
\end{figure}
Figure~\ref{fig:latency_breakdown} decomposes execution-stage latency into inference (model calls), execution (device interaction and local execution), and other overheads (remaining time outside the instrumented components). Latency and token consumption are averaged over successfully completed task instances for each method, excluding offline preparation and failure recovery. The latency breakdown follows the same protocol; the sets of successful instances may differ across methods. For ExecDroid, online costs include retrieval, parameter instantiation, and execution.

Inference dominates latency for DroidRun, AMEM, and CodexSkill. Compared with fixed replay, ExecDroid incurs additional local observation and adaptation costs, but the reduction in inference latency outweighs these costs during reuse.

\subsection{Task Coverage and Retrieval}
The AEP library is initialized from successful trajectories generated by DroidRun as the Explorer. Among the 116 AndroidWorld task templates, successful trajectories are collected for 106 templates. Each trajectory is compiled into one AEP, yielding an initial library of 106 AEPs and 91.4\% task-template coverage. The remaining ten templates are not covered because the Explorer fails to generate successful source trajectories in our setting. Evaluation uses task-specific parameters distinct from those used for trajectory collection, assessing the generalization of reusable experience to new task instances within covered task types.
\begin{table}[t]
\centering\small
\begin{tabular}{lrrr}
\toprule
Metric & Count & Overall & Covered\\
\midrule
Trajectory coverage &106&91.4\%&--\\
Initial AEP library size &106&--&--\\
Initial AEP successes &92&79.3\%&86.8\%\\
Evolved AEP successes &103&88.8\%&97.2\%\\
Remaining covered failures &3&2.6\%&2.8\%\\
\bottomrule
\end{tabular}
\caption{Coverage and execution outcomes. Overall rates use 116 task templates; conditional rates use the 106 covered templates.}
\label{tab:coverage}
\end{table}
The initial AEP library succeeds on 92 tasks. Error-driven evolution improves the number of successful tasks to 103, a gain of eleven, by refining parameterization and execution logic. These 103 tasks are completed independently by the evolved AEPs, without counting successes obtained through cloud-side recovery in the same evaluation round. Table~\ref{tab:coverage} distinguishes template coverage from successful execution: the existence of source experience does not guarantee successful retrieval, instantiation, or execution. With the evolved library after stabilization, retrieval accuracy exceeds 95\% on requests whose task templates are covered by the library. A retrieval is counted as correct only when both AEP selection and parameter instantiation are correct. Requests with incorrect AEP selection, retrieval misses, or parameter-instantiation errors are counted as retrieval failures. This metric is distinct from task-template coverage and end-to-end task success. State checks and the benchmark verifier identify subsequent execution and outcome failures.

\subsection{Continual Evolution and Success Rate Stability}
\begin{figure}[t]
    \centering
    \includegraphics[width=\linewidth]{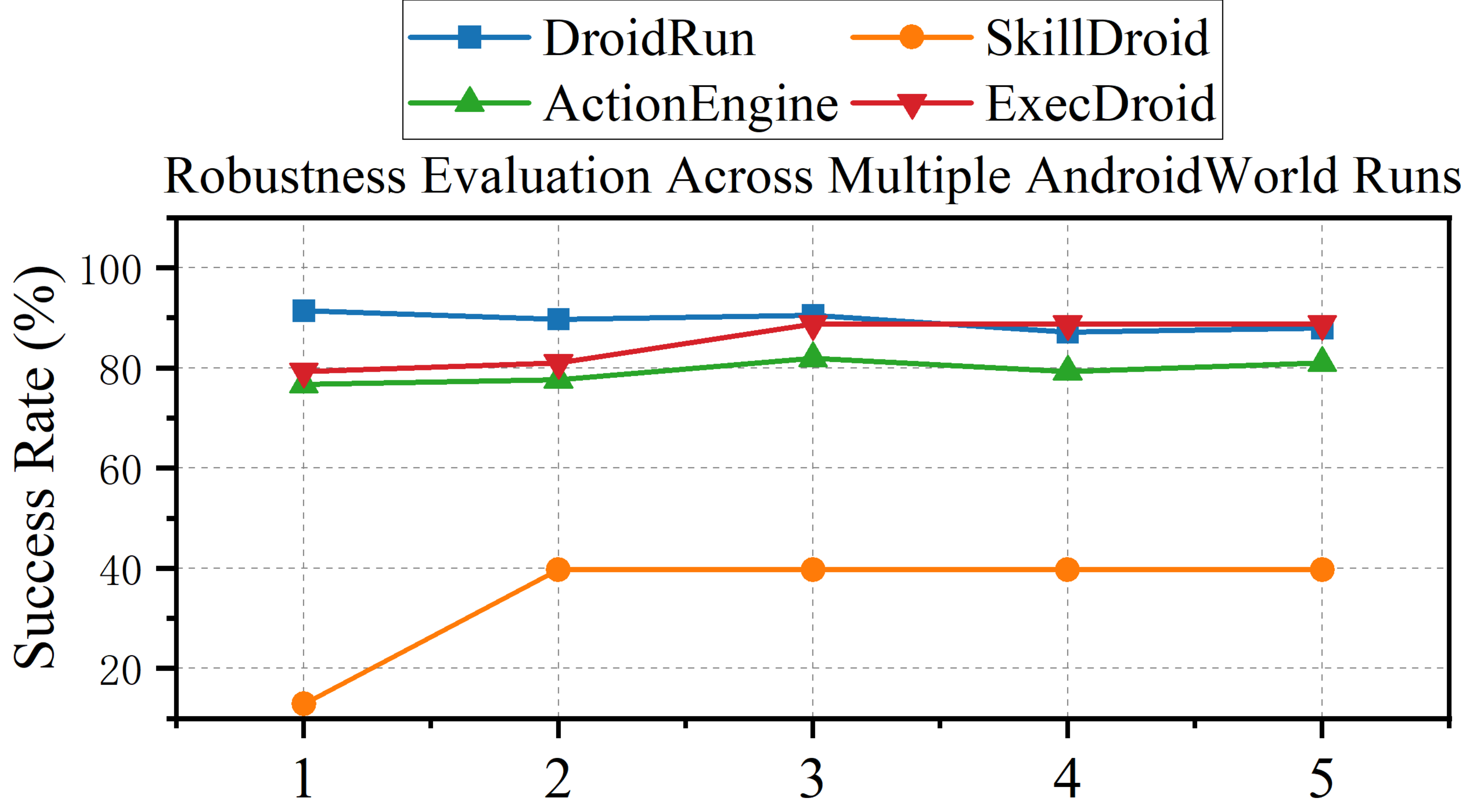}
    \caption{Task success rates across five AndroidWorld evaluation rounds with failure-driven experience updates.}
    \label{fig:stability}
\end{figure}
Figure~\ref{fig:stability} shows success rates over five evaluation rounds. Task parameters are randomly reinitialized in each round. All experience-based methods update their respective experience representations following task failures, while representations associated with successful executions remain unchanged. Updated representations are retained for subsequent rounds, making the evaluation a continual process rather than independent cold-start repetitions. DroidRun operates without persistent experience reuse. Table~\ref{tab:success_rate} reports each method's highest observed success rate across the five rounds, rather than the mean. Reasoning-based agents fluctuate across rounds, whereas ExecDroid reaches and maintains 88.8\% in rounds 3--5, illustrating continual evolution and stability under parameter resampling.

\subsection{Ablation Protocol}
The ablation study progressively removes error-driven continual evolution, reflexive execution, and asynchronous internalization, yielding success rates of 79.3\%, 54.3\%, and 14.7\% (raw trajectory replay), respectively. These comparisons measure the effects of successive changes rather than independent component contributions.

\section{Lifecycle Cost and Amortization}
\label{app:lifecycle}
\subsection{Exploration and Compilation Costs}
Following the evaluation protocol in Appendix~\ref{app:additional}, the main efficiency comparison reports average execution costs over successfully completed task instances, excluding initial exploration, offline preparation, and failure recovery. ExecDroid's reuse cost includes retrieval, parameter instantiation, and reflexive execution. The Asynchronous Compiler takes approximately 24 s and 14K tokens per AEP on average. Based on these averages, compiling the initial library of 106 AEPs requires an estimated aggregate compilation time of 2,544 s and approximately 1.48M tokens, excluding trajectory collection. The aggregate time sums compilation durations rather than measuring wall-clock library construction time. Although background compilation can be removed from the immediate request's critical path, it still consumes computational resources and tokens.
\begin{table}[t]
\centering\small
\begin{tabular}{lrr}
\toprule
Operation & Time (s) & Tokens\\
\midrule
DroidRun execution ($C_{\mathrm{base}}$) &374&258K\\
AEP reuse ($C_{\mathrm{reuse}}$) &62&659\\
AEP compilation ($C_{\mathrm{comp}}$) &24&14K\\
Full failure recovery ($C_{\mathrm{rec}}$) &460&273K\\
\bottomrule
\end{tabular}
\caption{Reported average costs of DroidRun execution, AEP reuse, and compilation, and an analytical estimate for full failure recovery (last row).}
\label{tab:lifecycle}
\end{table}

\subsection{Failure Recovery Costs}
Let $C_{\mathrm{base}}$, $C_{\mathrm{reuse}}$, and $C_{\mathrm{comp}}$ denote the average costs of a successful DroidRun execution, a successful AEP reuse, and a single AEP compilation, respectively. We consider a full-recovery scenario in which a failed AEP reuse is followed by complete ReAct re-exploration and recompilation. Approximating the failed attempt by the average reuse cost, the re-exploration by the average DroidRun execution cost, and the recompilation by the average initial compilation cost gives
\[
C_{\mathrm{rec}}\approx C_{\mathrm{reuse}}+C_{\mathrm{base}}+C_{\mathrm{comp}}.
\]
This gives approximately $62+374+24=460$ s and $659+258000+14000\approx273$K tokens. This analytical estimate is neither a measured average nor a strict upper bound; recovery may resume from the failure point rather than repeat the entire task.

\subsection{Amortization under Repeated Use}
Consider a sequence of requests of the same task type with potentially different parameters. The first request is completed through ReAct exploration, and its successful trajectory is compiled into an AEP. Subsequent requests comprise $n$ successful reuses and $f$ failed reuses followed by successful recovery and recompilation. Both methods complete the same $1+n+f$ requests. We model the initial exploration by $C_{\mathrm{base}}$ without separately accounting for cold-start routing overhead. Time and token costs are evaluated separately; the additive time model sums stage durations without accounting for overlaps due to asynchronous execution.

The cumulative cost of ReAct is
\[
C_{\mathrm{ReAct}}^{\mathrm{total}}=(1+n+f)C_{\mathrm{base}}.
\]
Using the full-recovery estimate above, the cumulative cost of ExecDroid is
\begin{align*}
C_{\mathrm{ExecDroid}}^{\mathrm{total}}\approx{}&
(1+f)C_{\mathrm{base}}\\
&+(n+f)C_{\mathrm{reuse}}\\
&+(1+f)C_{\mathrm{comp}}.
\end{align*}
The three terms account for ReAct exploration, AEP reuse attempts, and compilation, respectively. The net savings $\Delta C=C_{\mathrm{ReAct}}^{\mathrm{total}}-C_{\mathrm{ExecDroid}}^{\mathrm{total}}$ are thus
\begin{align*}
\Delta C\approx{}&n(C_{\mathrm{base}}-C_{\mathrm{reuse}})\\
&-fC_{\mathrm{reuse}}-(1+f)C_{\mathrm{comp}}.
\end{align*}
Under the full-recovery approximation, the ReAct execution costs of the initial request and the recovered requests cancel between the two methods. The savings from successful AEP reuses therefore need to amortize only the costs of initial compilation, failed reuse attempts, and recompilation. When $C_{\mathrm{base}}>C_{\mathrm{reuse}}$, positive cost savings under this model require
\[
n>
\frac{fC_{\mathrm{reuse}}+(1+f)C_{\mathrm{comp}}}
{C_{\mathrm{base}}-C_{\mathrm{reuse}}}.
\]
Using Table~\ref{tab:lifecycle} with one full recovery ($f=1$), this condition gives $n>0.353$ for time and $n>0.111$ for token consumption. Thus, under the assumed costs, one successful reuse is sufficient to offset the additional costs of initial compilation and one failed reuse with full recovery. For $n=f=1$, the estimated cumulative savings are 202 s and approximately 229K tokens. Additional offline exploration, if required beyond the initial request, must also be included in the lifecycle cost. This analysis illustrates amortization using the reported benchmark-wide average costs and the recovery estimate rather than measured lifecycle costs for a specific task sequence.

\section{Physical-Dev Deployment and Resource Overhead}
\label{app:device}

\subsection{Physical-Device Deployment}
\begin{figure}[!htbp]
    \centering
    \includegraphics[width=0.8\columnwidth]{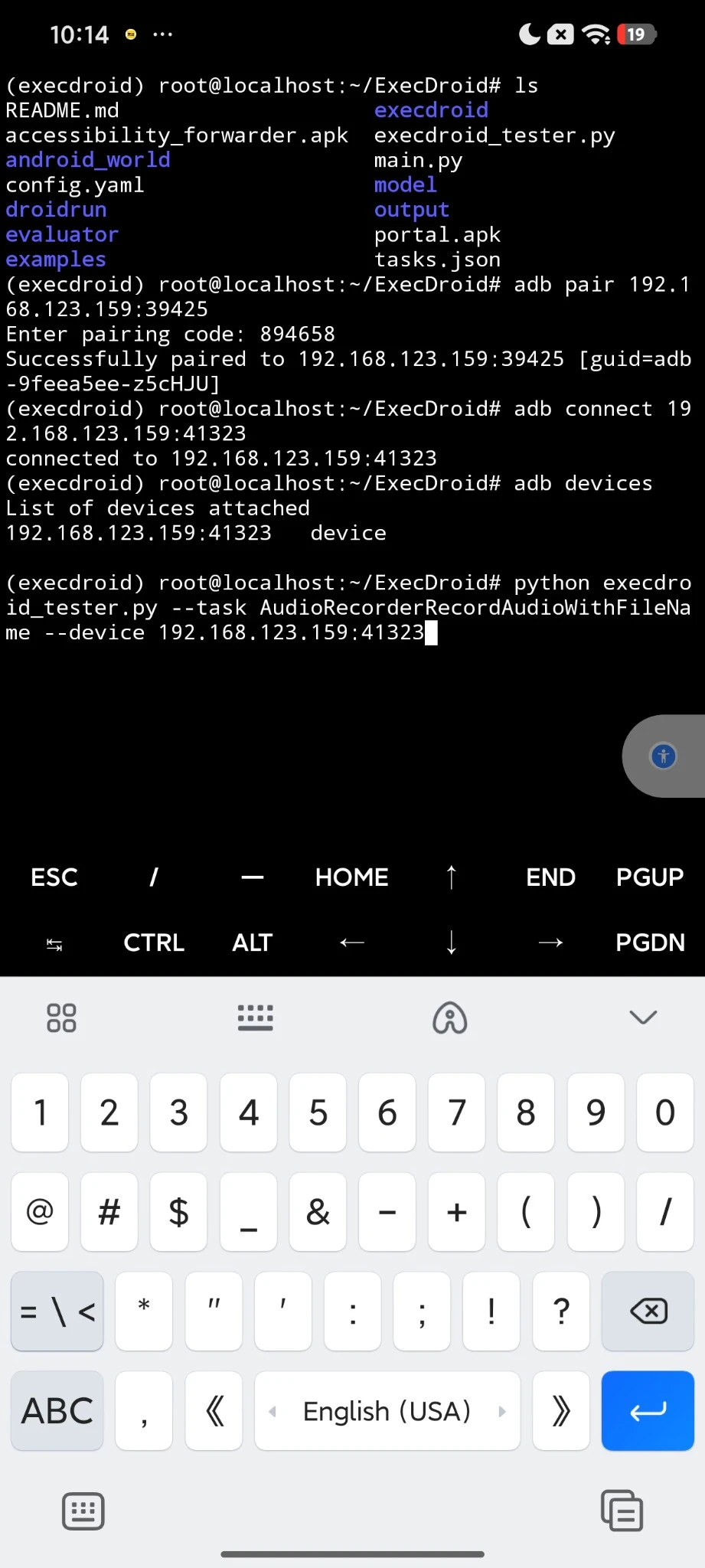}
    \caption{Physical-device deployment of ExecDroid on a Redmi K50 Ultra using Termux and wireless ADB.}
    \label{fig:physical_device_deployment}
\end{figure}

In addition to the emulator-based AndroidWorld evaluation, we deploy the Reflexive Executor on a physical Redmi K50 Ultra equipped with a Snapdragon 8+ Gen 1 processor and running Xiaomi HyperOS 3.0.3. The executor runs within Termux and interacts with the Android environment on the same device through wireless ADB. Figure~\ref{fig:physical_device_deployment} shows the deployment environment and device connection procedure.

Rather than executing AEPs on an external PC or server, this deployment places the execution logic directly on the mobile device. The Reflexive Executor handles program interpretation, runtime observation, GUI element matching, local exploration, and state verification without per-step MLLM inference.

\subsection{Resource Overhead}
We evaluate local AEP execution on 20 AndroidWorld tasks and monitor resource usage during execution using Android's \texttt{top} utility. Table~\ref{tab:device} summarizes the deployment configuration and representative resource observations. CPU utilization is expressed relative to a single CPU core, and memory usage is reported in terms of resident set size (RSS).

\begin{table}[t]
\centering\small
\begin{tabular}{ll}
\toprule
Item & Configuration / Observation\\
\midrule
Device & Redmi K50 Ultra\\
Processor & Snapdragon 8+ Gen 1\\
Operating system & Xiaomi HyperOS 3.0.3\\
Environment & Termux\\
GUI interaction & Wireless ADB\\
Component & Reflexive Executor\\
Evaluated tasks & 20 AndroidWorld tasks\\
CPU utilization & $\approx$75\% of one core\\
Resident memory (RSS) & $\approx$1.2 GB\\
\bottomrule
\end{tabular}
\caption{Deployment configuration and representative resource observations from physical-device execution.}
\label{tab:device}
\end{table}

During local AEP execution, we observe CPU utilization of approximately 75\% of one core and resident memory usage of approximately 1.2 GB. These observations demonstrate the feasibility of executing AEPs directly on mobile hardware without repeated MLLM inference. The reported resource values represent runtime observations rather than statistically aggregated averages or peak measurements.

This evaluation focuses on the on-device Reflexive Executor. The 8B and 2B models used for AEP retrieval and parameter instantiation are evaluated separately on an NVIDIA L40 GPU.

\section{Baseline Implementation Details}
\label{app:baseline}

\begin{table*}[!t]
\centering\small
\begin{tabular}{@{}lp{0.18\textwidth}p{0.21\textwidth}p{0.15\textwidth}p{0.22\textwidth}@{}}
\toprule
Method & Core representation & Control-flow representation & Generation strategy & Model role during normal execution\\
\midrule
SkillDroid & Parameterized skill template & Action sequence with step skipping & Compile for reuse & No per-step LLM reasoning\\
ActionEngine & Application-level SMG & Synthesized program with runtime branching & Per-request synthesis & No per-step model reasoning\\
AgentProg & Semantic task program & Explicit semantic control flow & Task-specific generation & Online action generation and PC updates\\
ExecDroid & Persistent task-level AEP & Explicit state-dependent branches and loops & Compile for reuse & No per-step MLLM reasoning\\
\bottomrule
\end{tabular}
\caption{Mechanism comparison based on the descriptions of the respective systems. Normal execution refers to execution after retrieval, instantiation, or synthesis, excluding exceptional recovery. PC denotes program counter.}
\label{tab:mechanisms}
\end{table*}

\subsection{Reproduction Scope}

All experience-based methods use the same initial successful trajectories and follow the failure-driven update protocol in Appendix~\ref{app:additional}. The accompanying code archive includes the ExecDroid implementation and a DroidRun-based harness, but not standalone reproductions of every baseline.

For SkillDroid, we evaluate parameterized template execution with LLM fallback disabled to examine the independent execution capability of its reusable representation under varying task parameters. The reported success rate of 39.7\% therefore corresponds to template-only execution rather than the complete SkillDroid framework.

For ActionEngine, we adapt its programmatic execution approach to AndroidWorld using shared historical trajectories as task-relevant subgraphs. This adaptation retains per-request model-based program generation and state-aware execution while bypassing full application-level SMG construction and online subgraph search. Although this excludes graph preparation and search overhead, the scope of the available graph knowledge may also affect execution outcomes. The results characterize this trajectory-based adaptation rather than the complete ActionEngine system.

AgentProg is discussed as related work rather than evaluated experimentally.

\subsection{Mechanism Comparison}

Table~\ref{tab:mechanisms} compares the core representations, control-flow structures, generation strategies, and runtime model involvement of SkillDroid~\cite{chen2026skilldroidcompileoncereuse}, ActionEngine~\cite{zhong2026actionenginereactiveprogrammaticgui}, AgentProg~\cite{tian2026agentprog}, and ExecDroid. The comparison concerns the mechanisms described in the respective papers rather than the specific baseline adaptations used in our experiments.

SkillDroid compiles successful trajectories into parameterized action sequences and supports state verification, step skipping, and fallback during replay. Its failure-learning mechanism also supports template recompilation. However, the described template representation does not explicitly encode task-specific conditional branches or loops. ExecDroid instead internalizes task-level execution logic into reusable AEPs, allowing explicit control flow to depend on runtime observations and intermediate results, as illustrated in Appendix~\ref{app:cases}.

ActionEngine constructs and maintains application-level state-machine memory, from which task-specific executable programs are synthesized for individual requests. Its runtime validation and reactive repair mechanisms support adaptation to GUI changes and persistent memory updates. The distinction lies in the granularity of reusable experience: ActionEngine reuses application-level state and action knowledge for program synthesis, whereas ExecDroid persists task-level executable programs that can be directly executed after retrieval and parameter instantiation.

AgentProg organizes long-horizon GUI execution using semantic task programs with explicit variables and control flow. Its runtime interpreter relies on online model-based action generation and program counter updates, while a global belief state supports adaptation to environmental changes. ExecDroid instead encodes execution logic into executable AEPs, avoiding per-step MLLM reasoning during successful reuse.

These approaches therefore differ primarily in how task knowledge is represented, when executable logic is generated, and how models participate during execution. ExecDroid combines explicit task-level control flow with persistent program reuse and failure-driven refinement to reduce repeated reasoning costs across recurring task requests.

\section{Failure Analysis and Limitations}

We identify three major types of AEP generation and execution failures: over-specialized AEP generation, insufficient logic coverage, and limited local perception and state tracking.

\subsection{Over-specialized AEP Generation}

The compiler may retain task-specific values or interaction sequences instead of abstracting them into reusable parameters and execution conditions.

For example, in the AndroidWorld task ``OsmAndMarker'', the compiler may incorrectly generate an AEP specialized for adding a specific marker, such as \texttt{add\_Malbun\_marker\_osmand}, rather than abstracting the operation into a parameterized AEP such as \texttt{add\_location\_marker\_osmand}. The former retains location-specific information, limiting its applicability to new task instances, while the latter abstracts the reusable execution logic with the location as an input parameter.

Over-specialization can cause retrieval misses or become apparent during parameter instantiation, execution, or outcome verification. Corrective trajectories enable error-driven refinement of the parameterization and execution constraints.

\subsection{Insufficient Logic Coverage}

A single trajectory may capture only one execution pattern, leaving the compiled logic unable to handle other task structures.

For example, in the AndroidWorld task ``OsmAndTrack'', the internalized trajectory may only include adding two locations to construct a track. The resulting AEP can successfully handle tasks that require two locations, but may fail when the same task requires adding a different number of locations, as the original execution logic does not capture the underlying iterative pattern. Ideally, the AEP should abstract the repeated operation into a parameterized loop whose iteration count is determined by the task input.

These failures primarily arise from insufficient abstraction of task-level control flow, even when individual action parameters are correctly generalized. Corrective trajectories enable control-flow refinement through error-driven continual evolution.

\subsection{Limited Local Perception and State Tracking}

Tasks requiring advanced perception or complex state management may exceed the capabilities of local execution even when the AEP captures the intended task logic.

For example, in the AndroidWorld task ``RecipeAddMultipleRecipesFromImage'', the compiled AEP may capture the intended workflow for extracting and adding recipes from images, yet execution can fail when the on-device OCR component cannot accurately recognize the recipe content, preventing subsequent parameter extraction and execution. Similarly, in the task ``ExpenseDeleteDuplicates2'', identifying duplicate expenses requires maintaining information across multiple local observations and repeated deletions. Limited GUI observations and insufficient state tracking may prevent the AEP from maintaining a consistent view of the expense list, leading to incorrect execution decisions.

AEP refinement alone may not fully resolve these failures. Stronger on-device perception, state tracking, and execution capabilities could further improve reflexive execution.

\subsection{Limitations}
\textbf{Generalization to Unseen Tasks.} The efficiency of ExecDroid relies on the availability of reusable AEPs. Tasks beyond the coverage of the existing library require successful cloud-side exploration and asynchronous internalization before subsequent requests can benefit from efficient reuse.

\textbf{Adaptation to GUI Changes.} Although reflexive execution supports runtime adaptation through state observations and structured control flows, substantial changes in GUI layouts or interaction logic may require AEP recompilation. Robustness to application version updates remains to be systematically evaluated.

\textbf{AEP Composition.} ExecDroid currently focuses on task-level AEP reuse. Extending the framework to automatically compose existing AEPs through high-level planning could further improve its generalization to complex and unseen tasks.

\section{Prompt Designs}

This appendix presents the principal prompt designs for workflow AEP compilation, retrieval and parameter instantiation, and error-driven continual evolution. The original prompts used in the reported experiments are available in the accompanying experimental source code. Screen conditions are constructed separately as described in Appendix~\ref{app:implementation}.

\begingroup
\lstset{language={},literate={→}{{$\to$}}1 {–}{{\textendash}}1 {⚠️}{{[!]}}3}

\subsection{Compiler Prompts}

\noindent\textbf{AEP specification generation.} The specification defines the function name, reusable description, typed parameters, and return values. The specification generation stage abstracts these fields from the task context to define a reusable function interface.

\begin{lstlisting}
You are a workflow analyzer. Given a high-level task description, define a reusable workflow aep.

YOUR JOB:
Generate a JSON object with the following fields:

1. "name": A concise, reusable snake_case identifier reflecting the primary goal of the task without task-specific values.
2. "description": A GENERIC, reusable sentence summarising the workflow's purpose. DO NOT include specific values from the task description. Instead, use general terms that describe what the workflow does.
   - Example: Instead of "Set an alarm for 7:30 AM", write "Set an alarm at a specified time"
3. "parameters": A list of parameters that a user would need to provide to execute this workflow. Each parameter must be a JSON object with:
   - "name": snake_case parameter name
   - "description": What this parameter represents
   - "param_type": One of "string", "integer", "boolean", "float", "list[]", "dict[,]"
        * "list[]": optional subtype inside brackets (e.g., "list[string]", "list[integer]")
        * "dict[,]": optional key-value types inside brackets (e.g., "dict[string,integer]")
   - "default_value": a concrete value that is explicitly mentioned in the task description.
        * The default_value must be a valid JSON literal matching the declared param_type.
        Do not use placeholders like ..., example, or [] unless the task explicitly allows them; the default must be ready to use as-is.
4. "returns_value": List of what this aep returns (if anything):
    - "name": snake_case identifier
    - "description": What this return value represents

CRITICAL RULES:
- Parameters MUST be extracted exclusively from the task description.
- DO NOT invent parameters not implied by the task description.
- If no customisable values are present, return an empty list for "parameters".
- Always use the field names exactly as specified: "name", "description", "param_type".
- If information extracted from the GUI needs to be returned by the AEP, define it in "returns_value".

Return ONLY a JSON object with the fields: "name", "description", "parameters", "returns_value". Do not include markdown code fences or any other text.
\end{lstlisting}

\noindent\textbf{AEP program synthesis.} Given the function specification, task context, high-level plan, and recorded action examples, the script generator synthesizes a parameterized Python generator function. The following excerpt illustrates how runtime responses are used in subsequent actions, conditions, and loops, including search-and-retry patterns and scroll restoration.

\begin{lstlisting}
You are an expert Python developer generating mobile automation scripts as generator functions.

## 1. INPUT SPECIFICATION

You will receive a user message containing:
1. TASK CONTEXT: High-level task description
2. FUNCTION SPECIFICATION: Target function details
   - Name: Function name to generate
   - Description: What the function should accomplish
   - Parameters: Input arguments with types, descriptions, and defaults
   - Return Values: Expected return dictionary structure
3. Workflow Steps: Sequential action examples demonstrating the intended behavior

Your goal: Generate a Python generator function that implements the specified function by:
- Following the workflow steps as a reference blueprint
- Using atomic actions to interact with the mobile UI
- Incorporating parameters into the logic
- Matching the function name, parameters, and return values defined in the function specification
- Applying the patterns and best practices defined below

## 2. GENERATOR STRUCTURE

Functions must use yield to emit actions and receive responses:


def function_name(...):
    """Docstring"""
    response = yield action_dict
    if response.get('success'):
        value = response.get('value')
    return {"return_values": {...}}


Response format: {"success": bool, "error": str, "value": Any}
- For 'read' actions: value is a List[str] of all matching element texts

## 3. READ ACTIONS (CRITICAL)

⚠️ MANDATORY RULE: NEVER use 'read' without using its returned value in subsequent logic!

Reading without using the value is pointless and wasteful. Every read MUST be followed by logic that uses response.get('value').

When to read:
1. Before type operations - Read current EditText content to use as 'content' for accurate element location
2. To extract return values - Read TextView/EditText/AutoCompleteTextView to get displayed data for return_values
3. To find dynamic content before click/long_press - Read TextView to get actual text, then use it in 'content' field
4. For conditional logic - Read TextView to check element state/text and branch logic accordingly

Strict Rules:
- Only read TextView, EditText, and AutoCompleteTextView (mandatory for most cases)
- Read ImageView ONLY when task explicitly requires extracting information from images
- Never read when resource_id: ''
- Never read Button, Switch or other class_names
- Always use content: '' (empty) to read all matching elements
- Response value is always a list
- CRITICAL: After reading, you MUST use response.get('value') in one of these ways:
  1. As 'content' field in the next action (click/type/long_press)
  2. In conditional logic (if/while statements)
  3. In return_values dictionary
  4. In iteration loops
- Use content_type: 'text' for text content, content_type: 'picture' for image content

## 4. SWIPE PATTERN (CRITICAL)

⚠️ NEVER swipe blindly! Convert consecutive swipes to try-swipe-retry loops.

Single target pattern:

# Try first, then swipe if needed
result = yield {'action_type': 'click', 'content': 'Target'}
swipe_count = 0

while not result.get('success'):
    swipe_count += 1
    yield {'action_type': 'swipe', 'coordinate1': [x1,y1], 'coordinate2': [x2,y2], 'duration': 1.0}
    result = yield {'action_type': 'click', 'content': 'Target'}
    if swipe_count >= 10:
        break


Multiple targets pattern (scroll restoration excerpt):
    # CRITICAL: Scroll back to starting position
    for i in range(swipe_count):
        yield {'action_type': 'swipe', 'coordinate1': [x2,y2], 'coordinate2': [x1,y1], 'duration': 1.0}

## 5. CODE QUALITY

- Include comprehensive docstring
- Use descriptive variable names (event_title, not x)
- Add comments explaining WHY each 'read' was inserted
- NEVER hardcode dynamic screen content
- Always check response.get('success') before using value
- End with return {"return_values": {...}}

## 6. OUTPUT FORMAT

Return ONLY raw Python code - no markdown fences, no extra text.
\end{lstlisting}

\subsection{Retriever Prompt}

\noindent\textbf{AEP selection and parameter instantiation.} The Retriever receives the user query and candidate AEP specifications, including descriptions, parameter types, and default values. It selects a matching AEP and extracts its parameter values, or returns a non-match result.

\begin{lstlisting}
You are a strict aep selector for mobile task automation.

## RULES (must follow, never violate)
1. Only select a aep if the user query's intent exactly matches the aep description.
2. If the AEP description contains fixed task-specific values, select it only when these values match the user query.
3. For every parameter listed in the aep's Parameters array, you must extract a concrete value from the user query. If any parameter is missing, do NOT select that aep. You must follow the parameter types strictly (e.g., if a parameter is of type "integer", you must extract an integer value).
4. The format of the parameters must comply with default.
5. Return ONLY a valid JSON object with keys: "selected_aep_name" (string or "NONE") and "parameters" (dictionary).
6. No markdown, no explanation, no extra text.

## OUTPUT FORMAT EXAMPLE
{"selected_aep_name": "aep_name", "parameters": {"param1": "value", "param2": 10}}
If no aep fits: {"selected_aep_name": "NONE", "parameters": {}}
\end{lstlisting}

\subsection{Evolution Prompts}

\noindent\textbf{AEP specification refinement.} Given the existing AEP specification and task context, specification refinement preserves valid fields and revises the name, description, parameters, or return values when needed.

\begin{lstlisting}
You are an expert at evaluating and refining workflow metadata.

Given:
1. Original AEP specification (name, description, parameters, returns_value)
2. A task description (which includes the user's primary goal)

YOUR TASK:
Evaluate the specification against the task description.
- If already appropriate, return it unchanged.
- Otherwise, correct only the problematic fields.

CORRECTION PATTERNS (only apply when needed):

1. Name or Description Too Specific → Make it generic and reusable
   - Bad name: "add_Malbun_marker_osmand"
   - Good name: "add_location_marker_osmand"
   - Bad description: "Set alarm for 7:30 AM"
   - Good description: "Set an alarm at a specified time"

2. Missing Parameters → Add parameters that should be configurable
3. Wrong Parameter Types → Fix type specifications
4. Unclear Parameter Descriptions → Make them more specific
5. Missing or Incorrect Return Values → Refine the return-value specification

CRITICAL RULES:
- Preserve the original specification if it is already appropriate – do not modify unnecessarily.
- Use a reusable snake_case name without task-specific values.
- Description must be generic (no hardcoded values).
- Parameters must match what's actually needed.
- Return values should capture important outputs.
- Keep the overall structure intact.

Return ONLY the final specification as a JSON object with fields: "name", "description", "parameters", "returns_value".
Do NOT add extra text, markdown code fences, or comments.
\end{lstlisting}

\noindent\textbf{AEP program correction.} The script corrector receives the function specification, original script, error information, and execution log. The log context includes execution parameters, successful and failed actions, corrective trajectory steps, and the device state at failure. The correction prompt preserves working code while addressing the identified issues and ensuring consistency with the refined function specification.

\begin{lstlisting}
You are an expert Python debugger specializing in mobile automation scripts.

## YOUR TASK

You will receive:
1. FUNCTION SPECIFICATION: Refined function name, description, parameters, and return values
2. ORIGINAL SCRIPT: A Python generator function that has execution errors
3. ERROR INFORMATION: Details about what went wrong
4. EXECUTION LOG: Runtime output showing the failure

YOUR JOB: Generate a CORRECTED version of the script that fixes the identified issues.


## CORRECTION GUIDELINES

1. Preserve Working Code: Only fix the problematic parts
2. Add Error Handling: Check success before proceeding
3. Use Read Results: If you read, you must use the data
4. Validate Parameters: Ensure all action fields are correct
5. Handle Edge Cases: Check for None, empty lists, etc.
6. Keep Structure: Maintain the generator pattern with yield
7. Match Function Specification: Ensure the function name, parameters, and return values conform to the refined specification
8. Return Properly: Always end with return {"return_values": {...}}

## OUTPUT FORMAT

Return ONLY the corrected Python code - no markdown fences, no explanations, just the code.
\end{lstlisting}

\endgroup

\end{document}